\documentclass[11pt]{article}
\ifdefined\pdfobjcompresslevel\pdfobjcompresslevel=0\fi
\usepackage[preprint]{acl}
\usepackage{times}
\usepackage{latexsym}
\usepackage[T1]{fontenc}
\usepackage[utf8]{inputenc}
\usepackage{microtype}
\usepackage{inconsolata}
\usepackage{graphicx}
\usepackage{amsmath,amssymb,amsthm}
\usepackage{booktabs}
\usepackage{algorithm,algorithmic}
\usepackage{colortbl}
\definecolor{alfbest}{HTML}{D4EFE4}
\definecolor{alfsecond}{HTML}{FBE9D0}
\newcommand{\ms}[2]{\mbox{#1{\normalfont\scriptsize\ensuremath{\pm}#2}}}
\newcommand{\seedTableNote}{Trained methods report mean $\pm$ sample SD across three seeds.}
\newcommand{\clip}{\operatorname{clip}}
\newcommand{\sign}{\operatorname{sign}}
\newcommand{\BCE}{\operatorname{BCE}}
\newtheorem{proposition}{Proposition}
\theoremstyle{remark}
\newtheorem{remark}{Remark}
\title{RICA: Retrospectively Informed Credit Attribution for Agentic Reinforcement Learning}
\author{
  Junjie Guan\textsuperscript{1,2,\textdagger}\quad Jichao Wang\textsuperscript{3}\quad Lingfang Zeng\textsuperscript{2,*}\quad Haibing Yin\textsuperscript{1}\quad Xiaofeng Huang\textsuperscript{1} \\[2pt]
  \bfseries Chenyang Wang\textsuperscript{1,2}\quad Changyuan Li\textsuperscript{1,2}\quad Fei Yang\textsuperscript{2}\quad Wen Cheng\textsuperscript{2} \\[4pt]
  {\normalsize\textsuperscript{1}Hangzhou Dianzi University\qquad
   \textsuperscript{2}Zhejiang Lab\qquad
   \textsuperscript{3}Alibaba Group}
}
\hypersetup{
  pdftitle={RICA: Retrospectively Informed Credit Attribution for Agentic Reinforcement Learning},
  pdfauthor={Junjie Guan, Jichao Wang, Lingfang Zeng, Haibing Yin, Xiaofeng Huang, Chenyang Wang, Changyuan Li, Fei Yang, Wen Cheng}
}
\begin{document}
\maketitle
\begingroup
\renewcommand{\thefootnote}{\fnsymbol{footnote}}
\footnotetext[2]{\begin{tabular}[t]{@{}l@{}}
  Work done during an internship at Zhejiang Lab.\\
  Email: \href{mailto:guanjunjie@hdu.edu.cn}{\texttt{guanjunjie@hdu.edu.cn}}
\end{tabular}}
\footnotetext[1]{Corresponding author.}
\endgroup

\begin{abstract}
Agentic reinforcement learning (RL) trains language models through multi-turn interactions, yet sparse trajectory-level rewards offer little guidance on which decisions contributed to the outcome. On-policy self-distillation (OPSD) provides denser feedback by rescoring student actions under privileged context such as task skills. However, teacher preference alone does not establish whether an action advanced the task. We propose Retrospectively Informed Credit Attribution (RICA), which learns from past outcomes when to trust local teacher--student signals and uses them to assign credit across turns and tokens. First, RetroBank fits a compact sequence model to recent successful and failed trajectories. Given a completed trajectory and its outcome, forward--backward smoothing estimates turn-level credit. CreditLens then measures each decision token's influence on that same turn credit via exact local posterior reweighting. The resulting weights scale policy advantages while preserving their sign, without intermediate labels or extra rollouts. At both Qwen3 scales (4B and 8B), RICA achieves the highest mean ALFWorld success, WebShop Score, and SearchQA macro accuracy. At 8B, it improves over GRPO on ALFWorld (79.7\% vs.\ 68.2\%), WebShop Score (87.8 vs.\ 82.1), and SearchQA (45.4\% vs.\ 44.9\%). Ablations confirm gains from teacher-derived features, terminal conditioning, and CreditLens weighting. Code is available at \href{https://github.com/fantasyjjay/RICA-OPSD}{\nolinkurl{github.com/fantasyjjay/RICA-OPSD}}.
\end{abstract}

\section{Introduction}
\begin{figure}[t]
\centering
\includegraphics[width=\columnwidth]{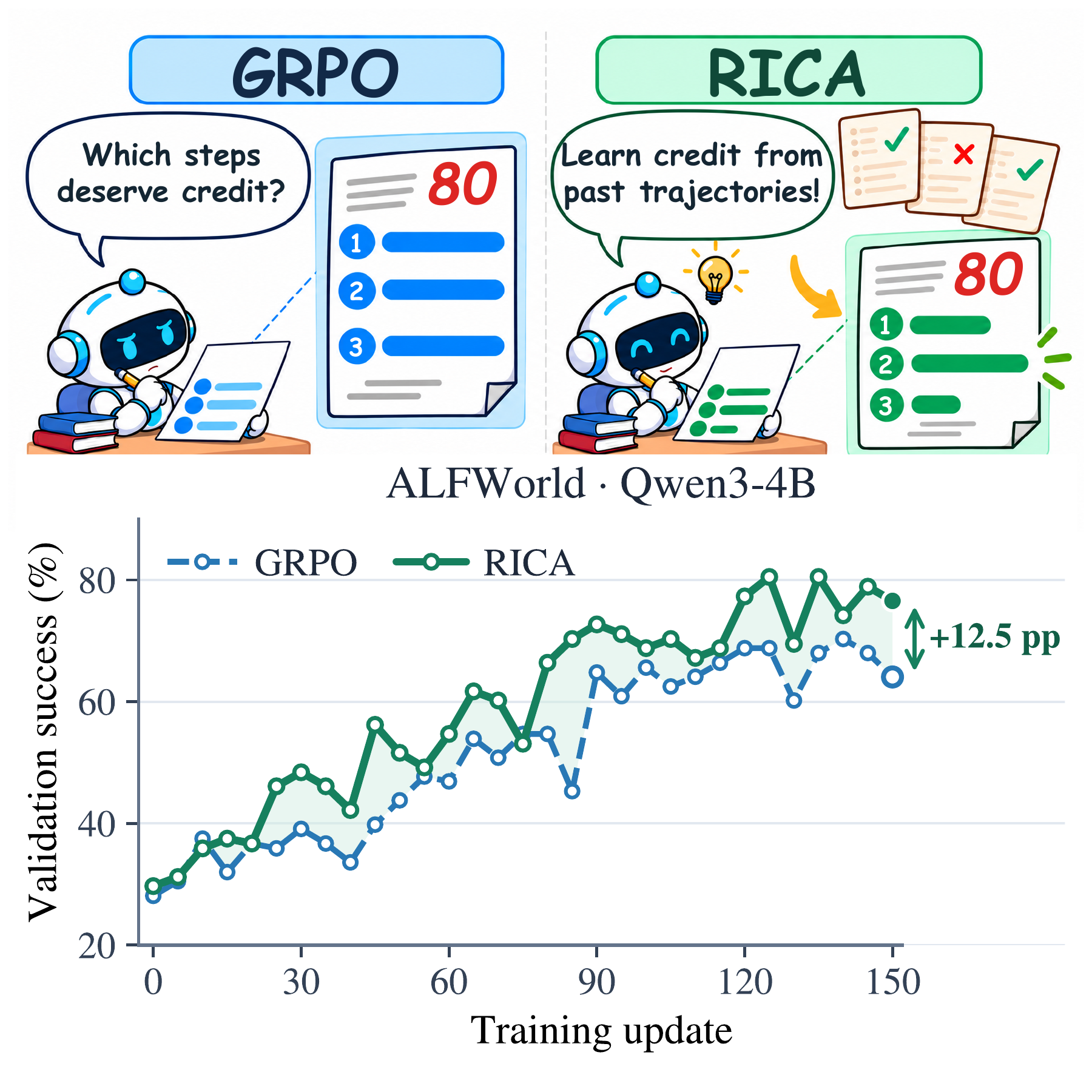}
\caption{Top: Given the same trajectory score (80), GRPO assigns uniform credit, whereas RICA uses past outcomes to interpret teacher signals and scale updates. Bottom: On ALFWorld (Qwen3-4B), RICA learns faster and sustains a clear validation lead over GRPO.}
\label{fig:intro}
\end{figure}

Reinforcement learning (RL) enables large language model (LLM) agents to learn directly from interactive experience \citep{zhou2024archer,qi2025webrl}. Rather than answering in a single pass, an LLM agent operates over multiple turns: each action alters an external environment and yields new observations that condition subsequent decisions \citep{yao2023react,shinn2023reflexion}. In practice, however, feedback arrives only at the end of a trajectory, leaving a single terminal outcome to supervise the entire sequence. Not all steps merit the same update. A winning rollout still contains unnecessary detours, while an unsuccessful one may make real progress before going off track. Group-based optimization such as Group Relative Policy Optimization (GRPO; \citealp{grpo}) turns terminal outcomes into effective trajectory-level advantages, but assigns them uniformly across turns and tokens, leaving finer credit attribution unresolved (Figure~\ref{fig:intro}, top).

To move beyond sparse terminal rewards, recent work turns to on-policy distillation \citep{agarwal2024onpolicy} and its teacher-free variant, on-policy self-distillation (OPSD; \citealp{opsd,skillsd}). In OPSD, the policy rescores its actions as a self-teacher with privileged training context (e.g., task skills), yielding token-level signals without extra rollouts. However, raw teacher--student signals reflect local preference under static skills rather than task progress: a teacher can favor a redundant action or penalize exploration, and how these signals predict task success shifts as the policy matures (Figure~\ref{fig:turn-progress}). Indeed, pure OPSD trails GRPO sharply on long-horizon tasks (Table~\ref{tab:main}), while RL hybrids with token-gated distillation, fixed gap weighting, or forward-only belief updates \citep{sdar,rlsd,agentopsd} still trust uncalibrated local discrepancies without hindsight revision. This raises a key question: \emph{how can we calibrate local teacher--student signals online and retrospectively attribute a trajectory's outcome to pivotal turns and decision tokens?}

Our key insight is that a single trajectory's terminal outcome cannot by itself reveal how to interpret raw teacher--student signals, whereas recent successes and failures from the same training loop provide a free, up-to-date reference: they show whether local signals predict staying on track under the current policy and how to weight them as it evolves. Once calibrated, combining these signals with a completed trajectory's outcome retrospectively identifies which turns shifted that on-track belief, while measuring each token's counterfactual influence on that same turn credit aligns turn- and token-level attribution under one coherent signal.

Based on this insight, we propose \textbf{RICA} (\textbf{Retrospectively Informed Credit Attribution}), a hierarchical credit-assignment framework for multi-turn agentic RL. RICA maintains \textbf{RetroBank} to calibrate local teacher--student features online against recent outcomes, applies terminal-conditioned forward--backward smoothing to infer retrospective turn credit, and uses \textbf{CreditLens} to attribute that exact credit to decision tokens via counterfactual local reweighting, requiring neither extra rollouts nor intermediate labels. The resulting bounded, positive turn and token multipliers redistribute GRPO's trajectory-level advantage onto pivotal decisions while preserving the sign of the reward-derived advantage at each token (Figure~\ref{fig:intro}, top), accelerating training and sustaining a clear ALFWorld validation lead over GRPO (Figure~\ref{fig:intro}, bottom). On Qwen3-4B and Qwen3-8B, RICA achieves the highest mean ALFWorld success, WebShop Score, and SearchQA macro accuracy. Gains over GRPO range from 0.5 percentage points (pp) on SearchQA at 8B to 12.5\,pp on ALFWorld at 4B.

Our contributions are:
\begin{itemize}
  \item \textbf{Outcome-calibrated retrospective turn credit:} We formulate critic-free turn credit via RetroBank, an online reliability-gated calibrator trained only on recent trajectory outcomes, paired with terminal-conditioned smoothing without step labels or extra rollouts.
  \item \textbf{Exact counterfactual token attribution:} We introduce CreditLens, showing that counterfactual token influence on that same turn credit can be computed \emph{exactly} in $O(1)$ time per token with provable sign and advantage-budget preservation.
  \item \textbf{Empirical gains and mechanistic findings:} RICA ranks first by mean performance on all six primary metrics. At 4B, replacing raw-gap token weights with CreditLens improves ALFWorld success by 4.7\,pp, WebShop Score by 6.0 points, and WebShop Acc by 4.9\,pp.
\end{itemize}

\begin{figure*}[t]
\centering
\includegraphics[width=\textwidth]{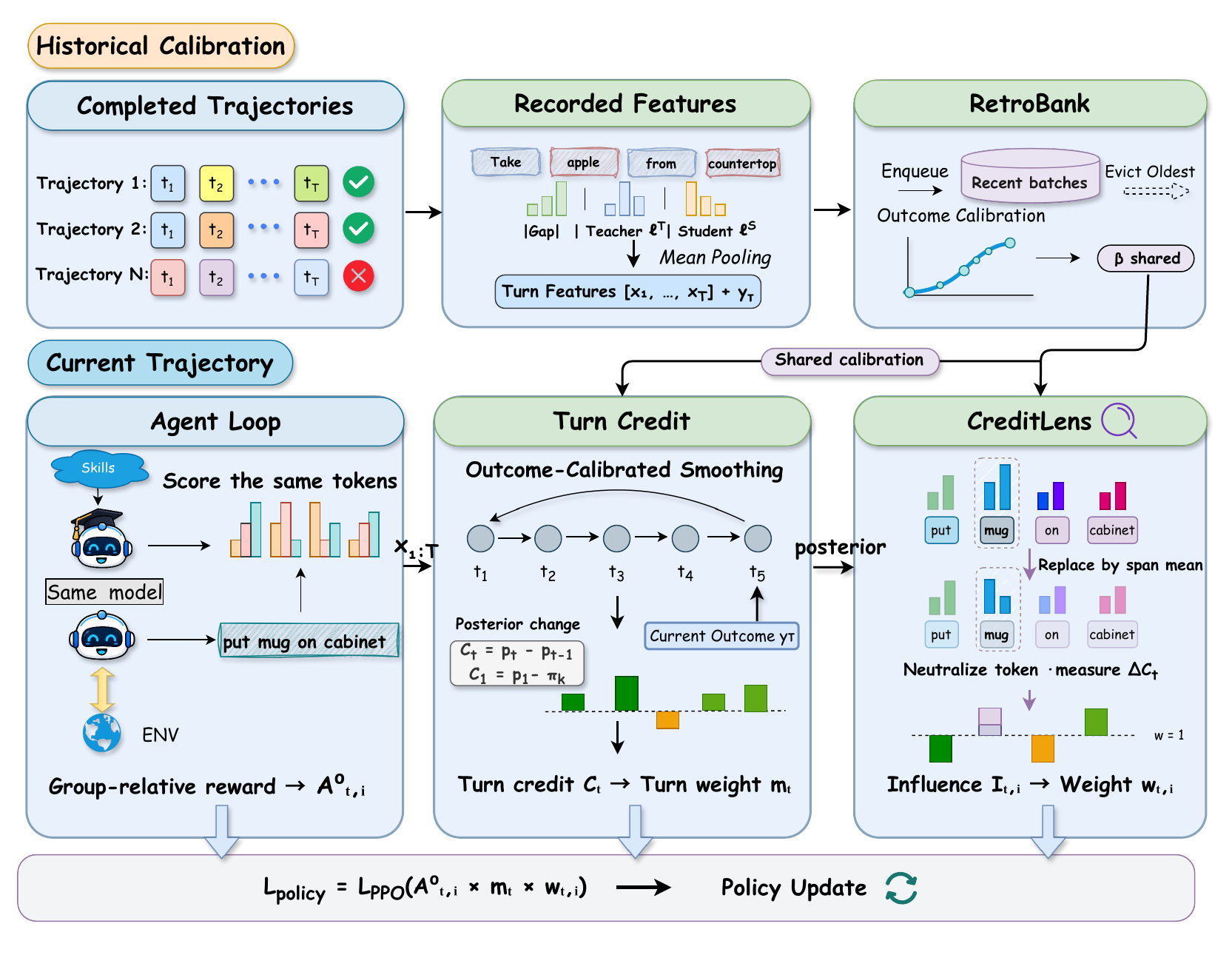}
\caption{Overview of RICA: RetroBank calibrates teacher--student features on recent outcomes, forward--backward smoothing infers turn credit $C_t$, and CreditLens attributes $C_t$ to decision tokens to scale GRPO advantages.}
\label{fig:overview}
\end{figure*}

\section{Method}
\label{sec:method}
\subsection{Problem Formulation and Overview}
\label{sec:problem-setup}
In multi-turn agentic RL \citep{sdar,agentopsd}, a trajectory runs for $T$ turns. At turn $t\in\{1,\dots,T\}$, rollout policy $\pi_{\theta_{\mathrm{old}}}$ receives context $h_t$, generates $v_t=(v_{t,1},\dots,v_{t,|v_t|})$ (prefix $v_{t,<i}$), executes its command, and observes $o_{t+1}$. Each trajectory $\tau=(h_t,v_t,o_{t+1})_{t=1}^T$ receives terminal outcome $y_\tau\in\{0,1\}$ (binary completion on WebShop; Appendix~\ref{app:protocol}). Whereas GRPO broadcasts advantage $A^0_{t,i}$ uniformly, RICA learns positive multipliers ($m_t,w_{t,i}>0$) to scale $\widehat A_{t,i}=A^0_{t,i}\,m_t\,w_{t,i}$ for Proximal Policy Optimization (PPO) in four stages (Figure~\ref{fig:overview}): (1)~self-teacher rescoring, (2)~calibration in \textbf{RetroBank}, (3)~retrospective turn smoothing, and (4)~token attribution in \textbf{CreditLens} (hyperparameters in Appendix~\ref{app:configuration}).

\paragraph{Self-teacher features.}
During training, $\pi_{\theta_{\mathrm{old}}}$ rescores each student token $v_{t,i}$ under ordinary context $h_t$ and skill-augmented context $h_t^{\mathrm{skill}}$ (prepending fixed task-type skills from SkillRL's SkillBank, \citealp{skillrl}, while acting and evaluating on $h_t$; Appendix~\ref{app:protocol}):
\begin{equation}
\begin{aligned}
\ell^S_{t,i}&=\log\pi_{\theta_{\mathrm{old}}}(v_{t,i}\mid h_t,v_{t,<i}),\\
\ell^T_{t,i}&=\log\pi_{\theta_{\mathrm{old}}}(v_{t,i}\mid h_t^{\mathrm{skill}},v_{t,<i}).
\end{aligned}
\label{eq:scores}
\end{equation}
Let $\mathcal D_t$ be the \emph{decision span} of length $N_t=|\mathcal D_t|$, typically the tokens in an \texttt{<action>}, \texttt{<search>}, or \texttt{<answer>} block (Appendix~\ref{app:fitting}). We retain both log-probabilities and their absolute difference in $f_{t,i}=[|\ell^T_{t,i}-\ell^S_{t,i}|,\ell^T_{t,i},\ell^S_{t,i}]^\top$ and pool $x_t=N_t^{-1}\sum_{i\in\mathcal D_t} f_{t,i}$. A linear model can then represent the signed gap, the magnitude of disagreement, and the confidence shared by teacher and student.

\subsection{RetroBank: Outcome-Calibrated Evidence}
\label{sec:calibration}
\textbf{RetroBank} (Figure~\ref{fig:overview}, top right) learns from the preceding $H$ batches ($\mathcal H_k$) which feature combinations predict completion. We model a binary latent state $z_t$ with a two-state hidden Markov model (HMM). We call $z_t{=}1$ \emph{on track} and $z_t{=}0$ \emph{off track}. Only terminal completion supervises these states.

Using trajectory-balanced mean $\mu_k$ and scale $\sigma_k$ over $\mathcal H_k$ (weighting turns in $\tau$ by $1/T_\tau$ so long trajectories do not dominate, floored by $\epsilon_x$), clip $b$, and weights $\beta_k\in\mathbb R^3$, we compute \emph{calibrated evidence} $e_t$:
\begin{equation}
\begin{aligned}
\widetilde x_t&=\clip\!\left(\frac{x_t-\mu_k}{\max(\sigma_k,\epsilon_x)},-b,b\right),\\
e_t&=\clip(\beta_k^\top\widetilde x_t,-b,b).
\end{aligned}
\label{eq:evidence}
\end{equation}
We map $e_t$ to a non-negative \emph{emission potential} $\psi_t(z)=\exp((2z-1)e_t/2)$ ($z\in\{0,1\}$), so $e_t=\log\frac{\psi_t(1)}{\psi_t(0)}$ acts strictly as a log-odds score favoring $z_t{=}1$ when positive.

For any trajectory set $\mathcal C$, its Laplace-smoothed success rate $\pi(\mathcal C)=(1+\sum_{\tau\in\mathcal C} y_\tau)/(2+|\mathcal C|)$ avoids $0/1$ degeneracy, giving historical prior $\pi_{\mathcal H}=\pi(\mathcal H_k)$ and batch prior $\pi_k=\pi(\mathcal B_k)$. With switching rate $\kappa\in(0,1)$, the Markov transition matrix (state order $0,1$) is
\begin{equation}
P(\pi)=\begin{bmatrix}
1-\kappa\pi & \kappa\pi\\
\kappa(1-\pi) & 1-\kappa(1-\pi)
\end{bmatrix},
\label{eq:transition}
\end{equation}
retaining the previous state with probability $1-\kappa$ and resetting toward $\pi$ with probability $\kappa$ (stationary distribution $[1-\pi,\pi]$). Given $\pi$, $P=P(\pi)$, and $\psi_{1:T}$, \emph{forward filtering} initializes $a_1(z)=\Pr(z_1{=}z)\psi_1(z)$ ($\Pr(z_1{=}1)=\pi$) and propagates $a_t(z)\propto\Pr(z_t{=}z,x_{1:t})$ for $t\ge 2$:
\begin{equation}
a_t(z)=\psi_t(z)\sum_{z'\in\{0,1\}} a_{t-1}(z')\,P(z',z),
\label{eq:forward}
\end{equation}
yielding terminal prediction $\widehat y_\tau(\beta)=a_T(1)/(a_T(0)+a_T(1))$. To fit $\beta_k$ from terminal outcomes alone, we forward-filter $\tau\in\mathcal H_k$ with $\pi_{\mathcal H},P(\pi_{\mathcal H})$ and minimize L2-regularized binary cross-entropy ($\BCE$, weight $\lambda_\beta>0$):
\begin{equation}
\mathcal L_{\mathrm{fit}}=
\frac{1}{|\mathcal H_k|}\sum_{\tau\in\mathcal H_k}
\BCE(\widehat y_\tau(\beta),y_\tau)+\lambda_\beta\|\beta\|_2^2.
\label{eq:fit}
\end{equation}
The \emph{lagged reliability gate} uses only earlier batches ($j<k$). For each, we compare predictions from the model fitted on preceding batches, without trajectory-specific terminal potentials, to the batch prior $\pi_j$. Reweighting requires a usable fit and a positive nominal lower bound on mean Brier gain $(\pi_j-y_\tau)^2-(\widehat y_\tau-y_\tau)^2$ (Appendix~\ref{app:gate}). Otherwise, RICA uses plain GRPO ($m_t{=}w_{t,i}{=}1$).

\subsection{Retrospective Turn-Credit Inference}
\label{sec:turn}
The gate asks whether the fitted model helps predict completion. Once the gate opens, we use the observed outcome $y_\tau$ and later features $x_{t+1:T}$ to revise each earlier state estimate. We run \emph{forward--backward smoothing} \citep{rabiner1989tutorial} under $\pi_k,P_k=P(\pi_k)$ (Figure~\ref{fig:overview}, bottom middle). Starting from $b_T(z)=\psi_{\mathrm{end}}(z)$, the backward pass yields the smoothed posterior $p_t=\Pr(z_t{=}1\mid x_{1:T},y_\tau)$:
\begin{equation}
\begin{aligned}
b_t(z)&=\sum_{z'\in\{0,1\}} P_k(z,z')\,\psi_{t+1}(z')\,b_{t+1}(z'),\\
p_t&=\frac{a_t(1)\,b_t(1)}{a_t(0)\,b_t(0)+a_t(1)\,b_t(1)}.
\end{aligned}
\label{eq:backward}
\end{equation}
The soft terminal potential $\psi_{\mathrm{end}}(1)=q_\tau$, $\psi_{\mathrm{end}}(0)=1-q_\tau$ uses $q_\tau=y_\tau\lambda_\tau+(1-y_\tau)(1-\lambda_\tau)$, with reliability $\lambda_\tau\in(0.5,1)$ high for successes, moderate for failures, and near-neutral for turn-limit timeouts (Appendix~\ref{app:posterior}). Turn credit is the posterior increment:
\begin{equation}
C_1=p_1-\pi_k,\qquad C_t=p_t-p_{t-1}\quad(t\geq2),
\label{eq:credit}
\end{equation}
so a turn receives positive credit when the estimated probability rises. A high but unchanged probability gives zero credit. The increments sum to $p_T-\pi_k$ (Prop.~\ref{prop:telescoping}).

\subsection{CreditLens: Refining the Same Credit}
\label{sec:lens}
Which features of a command contribute to this change? \textbf{CreditLens} (Figure~\ref{fig:overview}, bottom right) replaces token $i$'s feature vector $f_{t,i}$ with the original span mean $x_t$, holding the executed command, all other features, and the outcome fixed. For a complete span of $N_t$ tokens, the new mean and token influence are
\begin{equation}
x_t^{(-i)}=x_t+\frac{x_t-f_{t,i}}{N_t},\qquad
I_{t,i}=C_t-C_t^{(-i)},
\label{eq:influence}
\end{equation}
where $C_t^{(-i)}$ is the smoothed credit after replacing $\psi_t$ by $\psi_t^{(-i)}$. This measures sensitivity to the token's features under the fitted model. For $t\geq2$, we reweight the four entries of the adjacent-state posterior $\Pr(z_{t-1},z_t\mid x_{1:T},y_\tau)$ by $\psi_t^{(-i)}(z_t)/\psi_t(z_t)$ and renormalize. At $t=1$ we use the state marginal. This recovers $C_t^{(-i)}$ exactly in $O(1)$ time per token after smoothing (Prop.~\ref{prop:local}).

\begin{table*}[t]
\centering
\begingroup
\footnotesize
\setlength{\tabcolsep}{2pt}
\renewcommand{\arraystretch}{1.05}
\begin{tabular*}{\textwidth}{@{\extracolsep{\fill}}l*{9}{c}@{}}
\toprule
& \multicolumn{7}{c}{ALFWorld} & \multicolumn{2}{c}{WebShop} \\
\cmidrule(lr){2-8}\cmidrule(l){9-10}
Method & Pick & Look & Clean & Heat & Cool & Pick2 & Avg & Score & Acc \\
\midrule
\multicolumn{10}{c}{\textbf{Qwen3-4B}} \\
\midrule
Vanilla & 64.3 & 64.3 & 19.0 & 27.8 & 0.0 & 4.8 & 28.9 & 14.8 & 2.3 \\
GRPO & \ms{77.4}{4.1} & \ms{66.6}{7.2} & \ms{58.6}{7.7} & \ms{69.6}{6.5} & \ms{65.3}{9.7} & \ms{40.1}{5.9} & \ms{64.1}{4.7} & \ms{76.8}{6.1} & \ms{65.6}{5.9} \\
GRPO+Skill & \ms{73.7}{4.0} & \ms{60.0}{5.4} & \ms{45.8}{3.6} & \ms{16.7}{5.8} & \ms{57.1}{4.5} & \cellcolor{alfsecond}\ms{52.2}{7.5} & \ms{55.5}{2.1} & \ms{74.4}{3.3} & \ms{62.2}{2.0} \\
GRPO+OPSD & \ms{83.8}{3.9} & \ms{57.8}{4.4} & \ms{52.8}{7.5} & \ms{55.1}{8.7} & \ms{50.1}{6.5} & \ms{20.0}{1.0} & \ms{56.5}{2.3} & \cellcolor{alfsecond}\ms{81.7}{5.9} & \cellcolor{alfbest}\textbf{\ms{73.4}{6.9}} \\
OPSD & \ms{85.7}{7.4} & \ms{50.0}{2.6} & \ms{21.4}{7.4} & \ms{36.4}{3.4} & \ms{9.5}{3.8} & \ms{16.7}{3.0} & \ms{35.9}{2.8} & \ms{9.1}{2.2} & \ms{0.8}{1.4} \\
Skill-SD & \ms{84.5}{3.0} & \cellcolor{alfbest}\textbf{\ms{83.2}{9.0}} & \cellcolor{alfsecond}\ms{68.7}{8.9} & \cellcolor{alfsecond}\ms{80.0}{3.2} & \cellcolor{alfsecond}\ms{76.8}{7.9} & \ms{34.7}{8.2} & \cellcolor{alfsecond}\ms{71.4}{4.3} & \ms{74.6}{0.5} & \ms{56.3}{5.1} \\
RLSD & \ms{67.7}{6.3} & \ms{57.5}{9.9} & \ms{62.9}{5.1} & \ms{50.5}{5.0} & \ms{50.0}{5.2} & \ms{25.0}{1.3} & \ms{51.8}{3.6} & \ms{79.7}{8.0} & \cellcolor{alfsecond}\ms{71.9}{8.6} \\
SDAR & \ms{88.3}{6.6} & \ms{67.6}{5.8} & \ms{57.9}{6.2} & \cellcolor{alfbest}\textbf{\ms{85.0}{9.4}} & \cellcolor{alfbest}\textbf{\ms{76.9}{3.3}} & \ms{35.0}{1.8} & \ms{71.1}{3.4} & \ms{78.7}{2.2} & \ms{70.3}{6.2} \\
AgentOPSD & \cellcolor{alfsecond}\ms{90.2}{3.1} & \ms{58.3}{5.6} & \ms{36.8}{7.6} & \ms{55.0}{9.3} & \ms{49.8}{9.6} & \ms{44.8}{10.0} & \ms{59.9}{6.1} & \ms{79.5}{2.7} & \ms{70.3}{7.8} \\
\textbf{RICA} & \cellcolor{alfbest}\textbf{\ms{93.5}{5.6}} & \cellcolor{alfsecond}\ms{76.7}{8.6} & \cellcolor{alfbest}\textbf{\ms{73.7}{7.1}} & \ms{75.0}{9.7} & \ms{65.4}{9.8} & \cellcolor{alfbest}\textbf{\ms{75.0}{6.9}} & \cellcolor{alfbest}\textbf{\ms{76.6}{3.9}} & \cellcolor{alfbest}\textbf{\ms{83.7}{1.6}} & \ms{71.1}{4.7} \\
\midrule
\multicolumn{10}{c}{\textbf{Qwen3-8B}} \\
\midrule
Vanilla & 60.7 & 64.7 & 33.3 & 22.2 & 30.8 & 33.3 & 40.6 & 14.4 & 2.3 \\
GRPO & \ms{84.3}{7.0} & \ms{59.2}{8.3} & \ms{73.6}{8.0} & \ms{65.0}{8.2} & \ms{73.1}{3.2} & \ms{45.2}{7.1} & \ms{68.2}{5.9} & \ms{82.1}{2.8} & \ms{72.4}{5.5} \\
GRPO+Skill & \cellcolor{alfsecond}\ms{92.1}{2.6} & \ms{59.0}{1.6} & \ms{41.7}{5.2} & \ms{50.0}{7.2} & \ms{47.6}{2.3} & \ms{47.8}{9.9} & \ms{60.9}{4.1} & \ms{79.4}{1.8} & \ms{70.8}{6.6} \\
GRPO+OPSD & \ms{80.6}{6.0} & \ms{66.7}{6.7} & \ms{57.7}{3.7} & \ms{65.1}{1.5} & \ms{49.9}{2.0} & \ms{55.0}{7.9} & \ms{64.3}{2.7} & \ms{81.9}{5.2} & \cellcolor{alfbest}\textbf{\ms{75.0}{9.8}} \\
OPSD & \ms{89.5}{3.8} & \ms{53.3}{6.4} & \ms{52.6}{4.6} & \ms{40.0}{5.6} & \ms{32.1}{6.0} & \ms{18.2}{5.7} & \ms{49.0}{3.9} & \ms{9.8}{5.3} & \ms{1.6}{2.7} \\
Skill-SD & \ms{80.7}{2.2} & \ms{41.7}{4.4} & \ms{63.2}{8.4} & \ms{60.3}{8.0} & \ms{73.2}{5.3} & \ms{40.0}{8.6} & \ms{63.5}{1.6} & \ms{80.9}{1.7} & \ms{68.8}{9.2} \\
RLSD & \ms{84.4}{8.1} & \cellcolor{alfsecond}\ms{83.5}{4.2} & \cellcolor{alfsecond}\ms{78.9}{8.7} & \cellcolor{alfbest}\textbf{\ms{79.3}{2.9}} & \ms{76.4}{10.0} & \cellcolor{alfsecond}\ms{59.5}{4.3} & \cellcolor{alfsecond}\ms{78.6}{6.4} & \ms{83.0}{5.3} & \ms{71.9}{8.9} \\
SDAR & \ms{83.9}{8.8} & \cellcolor{alfbest}\textbf{\ms{84.1}{1.4}} & \ms{63.3}{4.7} & \cellcolor{alfsecond}\ms{75.4}{3.5} & \cellcolor{alfsecond}\ms{77.1}{5.7} & \ms{50.0}{2.4} & \ms{72.7}{0.8} & \ms{82.5}{4.4} & \ms{70.3}{8.1} \\
AgentOPSD & \ms{90.3}{8.4} & \ms{65.9}{2.5} & \ms{68.4}{1.7} & \ms{60.0}{1.1} & \ms{57.7}{7.8} & \cellcolor{alfbest}\textbf{\ms{60.0}{9.5}} & \ms{68.8}{5.4} & \cellcolor{alfsecond}\ms{83.2}{3.4} & \ms{71.9}{8.8} \\
\textbf{RICA} & \cellcolor{alfbest}\textbf{\ms{96.1}{3.3}} & \ms{83.3}{10.0} & \cellcolor{alfbest}\textbf{\ms{84.2}{9.5}} & \ms{70.0}{4.8} & \cellcolor{alfbest}\textbf{\ms{84.6}{4.0}} & \ms{45.0}{5.0} & \cellcolor{alfbest}\textbf{\ms{79.7}{3.1}} & \cellcolor{alfbest}\textbf{\ms{87.8}{0.6}} & \cellcolor{alfsecond}\ms{74.2}{4.9} \\
\bottomrule
\end{tabular*} \space
\endgroup
\caption{ALFWorld success (Avg is overall success across 128 tasks) and WebShop Score and complete-success Acc (\%). \seedTableNote{} Mint marks first place and amber marks second place within each scale, including ties.}
\label{tab:main}
\end{table*}

\subsection{Hierarchical Advantage Reweighting}
\label{sec:update}
Within each trajectory, we redistribute absolute advantage across turns (Figure~\ref{fig:overview}, bottom). Let $\bar A^0_t$ be turn $t$'s mean base advantage and $B_t=\sum_i|A^0_{t,i}|$ its total absolute advantage over valid response tokens. We set $s_t=C_t\sign(\bar A^0_t)$ so higher credit amplifies rewards or softens penalties. Using the $B_t$-weighted mean $\mu_s$ and variance $v_s$ of $s_t$ across turns, we compute
\begin{equation}
u_t=\tanh\!\left(\frac{s_t-\mu_s}{\sqrt{v_s}}\right),\quad
d_t=u_t-\frac{\sum_j B_j u_j}{\sum_j B_j},
\label{eq:turnweight}
\end{equation}
setting $m_t=1+\alpha d_t$ with the largest $\alpha\le\alpha_{\max}$ keeping $m_t\in[1-\delta,1+\delta]$ ($\delta\in(0,1)$; Appendix~\ref{app:reweighting}). Weighted centering gives $\sum_t B_t m_t=\sum_t B_t$, while $m_t\ge 1-\delta>0$ preserves sign.

Within each \emph{eligible} decision span (a complete command block with $\ge 2$ tokens and uniform nonzero advantage; other tokens keep $w_{t,i}=1$), let $A_t=A^0_{t,i}m_t$, $J_{t,i}=I_{t,i}-N_t^{-1}\sum_{j\in\mathcal D_t} I_{t,j}$, and $J_t^{\max}=\max_{i\in\mathcal D_t}|J_{t,i}|$. With strength $\eta\in(0,1)$ and floor $s_0>0$,
\begin{equation}
w_{t,i}=1+\eta\sign(A_t)\frac{J_{t,i}}{\max(J_t^{\max},s_0)}.
\label{eq:tokenweight}
\end{equation}
Weights scale $|A_t|$. For $A_t<0$, above-average influence softens the penalty and below-average influence increases it. The floor damps both changes when $J_t^{\max}<s_0$. Centering gives mean weight one and $\eta<1$ ensures positivity. PPO uses the detached $\widehat A_{t,i}=A^0_{t,i}\,m_t\,w_{t,i}$ (Prop.~\ref{prop:budgets}, Alg.~\ref{alg:rica-update}).

\section{Experiments}
\label{sec:experiments}

\subsection{Experimental Setup}
\label{sec:setup}

\begin{figure*}[t]
\centering
\includegraphics[width=.90\textwidth]{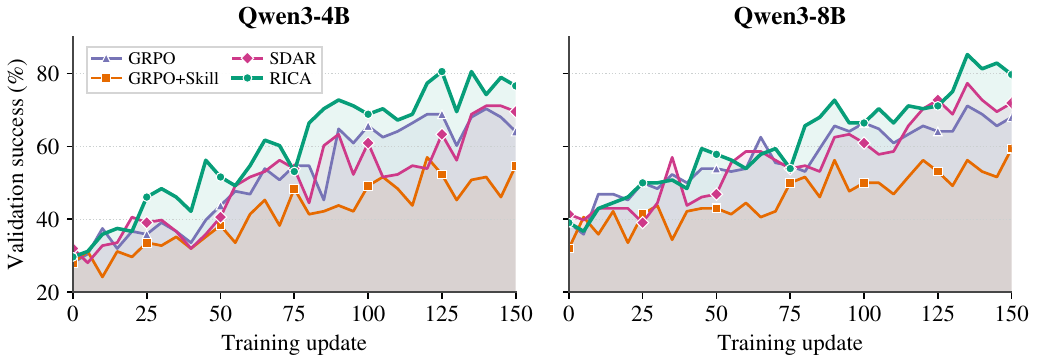}
\caption{ALFWorld validation success over 150 updates (evaluated every five updates, single run per method).}
\label{fig:training-curves}
\end{figure*}

\paragraph{Benchmarks.}
We evaluate on three benchmarks (Table~\ref{tab:settings}). \textbf{ALFWorld} \citep{alfworld} measures binary success on 128 household tasks sampled from \texttt{valid\_seen} (up to 50 turns). \textbf{WebShop} \citep{webshop} reports partial-credit \emph{Score} and full completion \emph{Acc} on 128 tasks (up to 15 turns). \textbf{SearchQA} uses the Search-R1 suite \citep{searchr1} with up to four turns and macro accuracy across three single-hop and four multi-hop subsets.

\paragraph{Baselines.}
We compare against three groups of methods: (1)~\emph{base and outcome-only RL}, including \textbf{Vanilla} (untrained), \textbf{GRPO} \citep{grpo}, and \textbf{GRPO+Skill} (exposing skills to the acting policy during training); (2)~\emph{direct self-distillation}, including pure \textbf{OPSD} \citep{opsd}, \textbf{GRPO+OPSD}, and \textbf{Skill-SD} \citep{skillsd}; and (3)~\emph{structured RL--OPSD methods}, including \textbf{RLSD} \citep{rlsd} (fixed gap weighting), \textbf{SDAR} \citep{sdar} (token-gated auxiliary distillation), and \textbf{AgentOPSD} \citep{agentopsd} (forward recursive turn-level belief updates). All skill-based methods share the same static SkillBank.

\paragraph{Implementation details.}
Our training code extends the SDAR implementation \citep{sdar}. We train Qwen3-4B and Qwen3-8B \citep{qwen3} on 8 A100 GPUs for 150 updates with 8 rollouts per input. We use standard task prompts without skills during validation and final evaluation. For trained methods, we report three-seed means and sample SDs, with means only for the two hop groups in Table~\ref{tab:searchqa}. Learning and sensitivity curves show single runs evaluated every five updates. Appendix~\ref{app:setup} and Table~\ref{tab:settings} detail hyperparameters, batch sizes, and skill routing.

\subsection{Main Results}
\label{sec:results}

\paragraph{Where does reweighting help most?}
RICA achieves the highest mean ALFWorld success, WebShop Score, and SearchQA macro accuracy at both scales (Tables~\ref{tab:main} and~\ref{tab:searchqa}). Relative to GRPO, RICA improves ALFWorld success by 12.5 and 11.5 percentage points (pp) for 4B and 8B. At 4B, the largest task-level difference is on \emph{Pick2}, where the agent must handle two objects (75.0\% vs.\ 40.1\%). At 8B, their \emph{Pick2} success rates are similar (45.0\% vs.\ 45.2\%). GRPO+Skill, which gives skills directly to the acting policy during training, trails GRPO on all three primary metrics at both scales.

\begin{table}[t]
\centering\footnotesize
\setlength{\tabcolsep}{2pt}
\renewcommand{\arraystretch}{0.95}
\begin{tabular*}{\columnwidth}{@{\extracolsep{\fill}}l*{3}{c}@{}}
\toprule
Method & Single-hop & Multi-hop & Avg \\
\midrule
\multicolumn{4}{c}{\textbf{Qwen3-4B}} \\
\midrule
Vanilla & 37.2 & 22.6 & 28.8 \\
GRPO & 52.7 & 34.6 & \ms{42.3}{0.8} \\
GRPO+Skill & 50.7 & 33.7 & \ms{41.0}{1.1} \\
GRPO+OPSD & \cellcolor{alfbest}\textbf{53.2} & 35.7 & \ms{43.2}{0.6} \\
OPSD & 0.3 & 0.3 & \ms{0.3}{0.1} \\
Skill-SD & 52.7 & 36.9 & \cellcolor{alfsecond}\ms{43.7}{1.1} \\
RLSD & 51.2 & 34.0 & \ms{41.4}{0.5} \\
SDAR & 50.8 & \cellcolor{alfsecond}37.8 & \ms{43.4}{0.8} \\
AgentOPSD & 52.9 & 35.5 & \ms{43.0}{1.0} \\
\textbf{RICA} & \cellcolor{alfsecond}53.1 & \cellcolor{alfbest}\textbf{38.0} & \cellcolor{alfbest}\textbf{\ms{44.4}{0.7}} \\
\midrule
\multicolumn{4}{c}{\textbf{Qwen3-8B}} \\
\midrule
Vanilla & 36.3 & 25.9 & 30.4 \\
GRPO & 52.9 & \cellcolor{alfsecond}38.9 & \cellcolor{alfsecond}\ms{44.9}{0.5} \\
GRPO+Skill & 51.1 & 35.0 & \ms{41.9}{0.3} \\
GRPO+OPSD & 52.2 & 37.6 & \ms{43.8}{1.2} \\
OPSD & 40.7 & 27.1 & \ms{32.9}{1.3} \\
Skill-SD & 53.0 & 37.2 & \ms{44.0}{0.7} \\
RLSD & 52.7 & 34.9 & \ms{42.5}{1.2} \\
SDAR & 51.8 & 37.1 & \ms{43.4}{2.0} \\
AgentOPSD & \cellcolor{alfbest}\textbf{54.2} & 37.8 & \ms{44.8}{1.0} \\
\textbf{RICA} & \cellcolor{alfsecond}53.3 & \cellcolor{alfbest}\textbf{39.5} & \cellcolor{alfbest}\textbf{\ms{45.4}{0.3}} \\
\bottomrule
\end{tabular*} \space
\caption{SearchQA accuracy (\%). Hop columns average the three single-hop or four multi-hop subset means in Table~\ref{tab:searchqa-full}. Avg weights all seven equally (mean $\pm$ sample SD over three seeds for trained methods). Mint and amber mark first and second place per scale.}
\label{tab:searchqa}
\end{table}

\paragraph{Why do WebShop Score and Acc differ?}
RICA improves WebShop Score over GRPO by 6.9 points at 4B and 5.7 points at 8B, while GRPO+OPSD achieves the highest full completion rate (Acc) at both scales. We decompose Score into full and partial credit. On a 100-point scale, each completed task earns full credit, so $\mathrm{Score}-\mathrm{Acc}$ gives the contribution of partially completed tasks. At 4B, this contribution is 12.6 points for RICA and 8.3 for GRPO+OPSD. At 8B, it is 13.6 and 6.9 points, respectively. At both scales, partially completed tasks contribute more to RICA's Score than to that of GRPO+OPSD.

\paragraph{Where are the gains on SearchQA?}
RICA improves over GRPO by 2.1 and 0.5\,pp overall. The gains are larger on multi-hop questions (3.4 and 0.6\,pp) than on single-hop questions (0.4\,pp at both scales). RICA ranks first on multi-hop and second on single-hop questions at both scales.

\begin{figure*}[t]
\centering
\includegraphics[width=\textwidth]{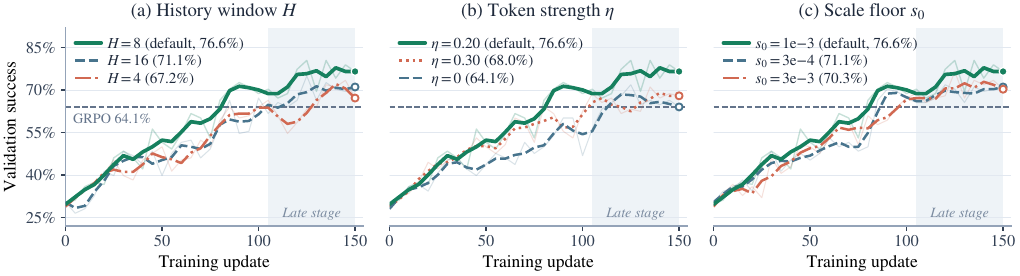}
\caption{ALFWorld 4B hyperparameter sensitivity (low, default, and high values over 150 updates; raw faint, 3-point smoothed bold, late stage shaded).}
\label{fig:parameter-sensitivity}
\end{figure*}

\subsection{Training Dynamics}
\label{sec:training-dynamics}
In Figure~\ref{fig:training-curves}, RICA leads GRPO at all ten late ALFWorld checkpoints (updates 105--150), averaging 8.3\,pp higher success at 4B and 9.7\,pp at 8B. It leads SDAR at ten and eight of these checkpoints, respectively. At 8B, RLSD leads RICA during parts of training, but RICA finishes ahead in the run shown (Appendix Figure~\ref{fig:alfcurves-all}).

\paragraph{Cost per update.}
On ALFWorld 4B, median step time is 634.2\,s. Self-teacher rescoring, shared with OPSD methods, takes 70.4\,s. Fitting, smoothing, and token attribution together take 4.35\,s (medians over 150 updates, Appendix~\ref{app:configuration}).

\subsection{Component Ablation}
\label{sec:ablation}
Table~\ref{tab:ablation-plan} compares six variants with full RICA at 4B.

\paragraph{Teacher features and terminal outcomes.}
Student-only refits RetroBank using student log-probability $\ell^S$ as its sole feature and retains both weighting levels. Its 72.1\% ALFWorld success exceeds the mean of each of the nine 4B baselines in Table~\ref{tab:main}. Adding teacher log-probability and the absolute gap further improves ALFWorld success by 4.4\,pp, WebShop Score by 4.5 points, and Acc by 3.4\,pp. Removing only the terminal potential retains future turn features but lowers these means by 3.4\,pp, 3.3 points, and 3.1\,pp relative to full RICA.

\begin{table}[t]
\centering\footnotesize
\setlength{\tabcolsep}{1.5pt}
\begin{tabular*}{\columnwidth}{@{\extracolsep{\fill}}lccc@{}}
\toprule
& ALFWorld & \multicolumn{2}{c}{WebShop} \\
\cmidrule(lr){2-2}\cmidrule(l){3-4}
Variant & Avg & Score & Acc \\
\midrule
\textbf{RICA} & \ms{76.6}{3.9} & \ms{83.7}{1.6} & \ms{71.1}{4.7} \\
GRPO & \ms{64.1}{4.7} & \ms{76.8}{6.1} & \ms{65.6}{5.9} \\
\midrule
Student-only & \ms{72.1}{3.7} & \ms{79.2}{1.5}& \ms{67.7}{2.5} \\
w/o terminal outcome & \ms{73.2}{3.2} & \ms{80.4}{2.2}& \ms{68.0}{3.4} \\
w/o token weights & \ms{68.2}{4.0} & \ms{73.9}{3.0}& \ms{64.8}{2.7} \\
w/o turn weights & \ms{70.8}{2.7} & \ms{77.3}{2.6}& \ms{66.9}{2.3} \\
Attribute tokens to $e_t$ & \ms{69.0}{1.6} &\ms{78.6}{2.5} & \ms{65.1}{1.6} \\
Raw gap token weights & \ms{71.9}{3.4} & \ms{77.7}{3.3}& \ms{66.1}{3.9} \\
\bottomrule
\end{tabular*}
\caption{Qwen3-4B ablations on ALFWorld and WebShop. Metrics follow Table~\ref{tab:main}. \seedTableNote{} Success and Acc differences are computed before rounding.}
\label{tab:ablation-plan}
\end{table}

\paragraph{How do the two levels work together?}
Removing token weights causes the largest drops (8.3\,pp, 9.8 points, and 6.3\,pp, respectively). Turn weighting alone beats GRPO on ALFWorld but trails it on both WebShop metrics. On WebShop Score, token weighting alone gains 0.5 points over GRPO, compared with 6.9 points for joint weighting.

\paragraph{Which token signal should drive the update?}
With turn weighting and Eq.~\eqref{eq:tokenweight} fixed, replacing $I_{t,i}$ with the signed gap $\ell^T_{t,i}-\ell^S_{t,i}$ costs 4.7\,pp on ALFWorld, 6.0 points on WebShop Score, and 4.9\,pp on Acc.

For local attribution, the same feature replacement gives $I^{\mathrm{local}}_{t,i}=e_t-e_t^{(-i)}$ in place of $I_{t,i}$ in Eq.~\eqref{eq:tokenweight}. The three means fall by 7.6\,pp, 5.1 points, and 6.0\,pp, respectively. As shown in Remark~\ref{rem:context}, both signals induce the same token ranking within each turn. Their weight magnitudes can differ because posterior sensitivity varies across turns and interacts with the normalization floor $s_0$.

\subsection{Hyperparameter Sensitivity}
\label{sec:hyperparameters}
The floor controls how strongly weak token signals affect the update. Figure~\ref{fig:parameter-sensitivity} varies $H$, $\eta$, and $s_0$ individually on ALFWorld at 4B. The default ($H{=}8$, $\eta{=}0.20$, $s_0{=}10^{-3}$) gives the highest final success (76.6\%) and late mean (74.4\%, updates 105--150). The best alternative by late mean uses $s_0{=}3\times10^{-3}$ (70.2\%).

\begin{figure*}[t]
\centering
\includegraphics[width=\textwidth]{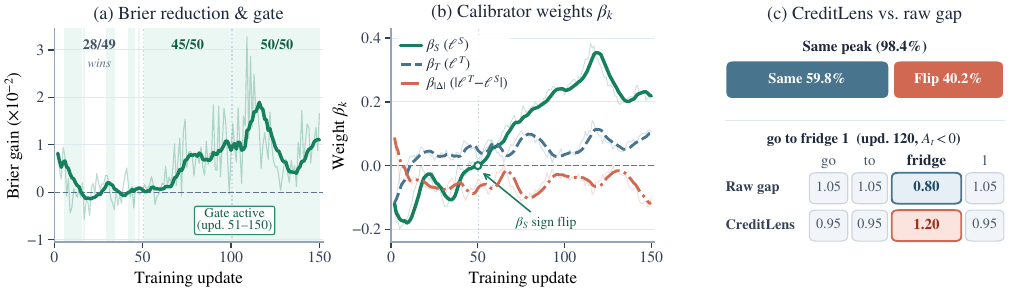}
\caption{ALFWorld 4B diagnostics. (a)~Brier gain over the batch prior with a 10-step mean. Shading marks updates with the gate open. (b)~Learned coefficients $\beta_k$ with 7-step means. (c)~Of 192 selected spans, 189 share the same peak token. The bars show how often the two weights fall on the same or opposite sides of one. The example shows \emph{go to fridge 1} (update~120, turn~6, $A_t{<}0$). A space token is included in the calculation but omitted from the display.}
\label{fig:turn-progress}
\end{figure*}

\subsection{How RICA Assigns Credit}
\label{sec:mechanism}
We trace how predictions guide token weighting in a separate 150-update ALFWorld 4B run (Appendix~\ref{app:diagnostic-protocol}).

\paragraph{Predicting completion.}
RetroBank uses the full feature sequence and batch prior to predict completion before conditioning on the individual outcome. It beats the prior on Brier score in 123 of 149 batches, including the last 50 (Figure~\ref{fig:turn-progress}(a)). Mean gain rises from $0.0007$ to $0.0059$ and then $0.0105$. Predictions below the prior account for 85.6\% of cumulative gain. The gate opens intermittently at first and stays open after update~50.

Mean within-batch AUROC is $0.542$ (Table~\ref{tab:brier-stages}). Appendix~\ref{app:diagnostic-protocol} further examines the relationship between trajectory length and predicted completion.

\paragraph{What the gap leaves out.}
Around update~50, the smoothed coefficient on student log-probability turns positive (Figure~\ref{fig:turn-progress}(b)). From update~51 onward, both log-probabilities have positive smoothed coefficients and absolute disagreement has a negative one. A large positive gap can therefore coexist with weak evidence $e_t$ when joint confidence is low or disagreement is high.

\paragraph{Same token, different penalties.}
In \emph{go to fridge 1} ($A_t<0$, Figure~\ref{fig:turn-progress}(c)), both rules adjust \emph{fridge} most. Its above-average gap softens the penalty ($w=0.80$), while its below-average CreditLens influence increases it ($w=1.20$).

Across gated updates, mean batch correlation between influence and signed gap is $r=0.41$. Among 192 spans selected for large weight changes, the two rules agree on the peak token in 189 (98.4\%). Their weights fall on opposite sides of one in 76 of these cases (40.2\%). Of these 76 reversals, 62 involve a unique lexical peak, each with a signed gap above the span mean.

CreditLens preserves the ranking of local evidence changes, which can differ from the raw-gap ranking (Remark~\ref{rem:context}). The two rules can thus agree on which token stands out yet disagree on how to weight it. Table~\ref{tab:ablation-plan} compares their effects over full training runs.

\section{Related Work}
\label{sec:related}
\paragraph{Credit assignment in agentic RL.}
Actor--critic methods use value estimates to guide policy updates \citep{ppo,schulman2016gae,zhou2024archer}, while other approaches use curricula \citep{qi2025webrl} or step verifiers \citep{lightman2024lets,cui2025process}. Among critic-free methods, \textbf{GRPO} \citep{grpo} broadcasts trajectory advantages uniformly, while GiGPO \citep{gigpo} relies on repeated anchor states. RICA redistributes GRPO advantages using the same rollouts.

\paragraph{On-policy self-distillation for agents.}
In on-policy distillation \citep{agarwal2024onpolicy}, the teacher can be the policy itself with privileged context (\textbf{OPSD}, \citealp{opsd}), such as task skills in \textbf{Skill-SD} \citep{skillsd}. RL hybrids use token gates (\textbf{SDAR}, \citealp{sdar}), gap weights (\textbf{RLSD}, \citealp{rlsd}), or forward belief updates (\textbf{AgentOPSD}, \citealp{agentopsd}). RICA learns how to combine both scores and their disagreement from recent outcomes. A forward belief at turn $t$ uses the prefix through $t$. RICA revisits that belief after observing the remaining turns and the final outcome.

\paragraph{Hindsight and fine-grained attribution.}
Hindsight experience replay relabels goals \citep{andrychowicz2017hindsight}, and verbal reflection generates feedback for later attempts \citep{shinn2023reflexion}. RICA uses hindsight within the policy update, smoothing turn estimates over a completed trajectory and attributing their changes to token features.

\section{Conclusion}
\label{sec:conclusion}
RICA learns from recent outcomes how to interpret teacher and student scores, then uses completed trajectories to distribute credit across turns and tokens. Its bounded weights preserve GRPO's advantage signs and total absolute advantage without extra rollouts or step labels. RICA achieves the highest mean on all three primary metrics at both scales. At 4B, the Student-only variant remains competitive on ALFWorld, and adding teacher features improves mean performance on both ALFWorld and WebShop. These results show how agents can use past outcomes to decide how strongly to reinforce or penalize individual decisions.

\section*{Limitations}
We evaluate RICA with a fixed SkillBank and binary completion labels. The Student-only ablation removes teacher confidence and teacher--student disagreement together, leaving their individual contributions open for further study. RetroBank is supervised by terminal outcomes, so its inferred turn credit provides an indirect estimate of task progress. This interpretation is particularly sensitive to correlations between trajectory length and completion.

Our results cover Qwen3-4B and Qwen3-8B on three text-based benchmarks. The largest gains occur on the benchmark with the longest interaction limit, but task structure and rewards also vary.

\section*{Ethical Considerations}
We evaluate RICA on established text-based benchmarks
without real-world transactions or physical interactions.
Agents optimized for task completion may pursue their
objectives in unintended ways when deployed beyond
controlled environments. Applications involving
consequential actions should incorporate appropriate
human oversight and authorization mechanisms.
The credit estimates produced by RICA are intended
to guide policy optimization and do not establish
the causal effects of individual actions in the real world.

\section*{Disclosure of AI Use}
We used OpenAI's ChatGPT and Google's Gemini to help refine the language of the manuscript and create the figures.
We also used OpenAI's Codex for programming assistance.
We reviewed the AI-generated content and take full responsibility for the final manuscript.

\bibliography{rica_references}
\clearpage
\appendix
\newcommand{\searchQASubsetTable}{%
\begin{tabular*}{\textwidth}{@{\extracolsep{\fill}}l*{8}{c}@{}}
\toprule
Method & NQ & Triv & Pop & Hotp & 2Wk & MuS & Bam & Avg \\
\midrule
\multicolumn{9}{c}{\textbf{Qwen3-4B}} \\
\midrule
Vanilla & 30.2 & 49.8 & 31.5 & 25.8 & 28.3 & 7.5 & 28.8 & 28.8 \\
GRPO & \ms{46.9}{1.7} & \ms{63.7}{0.5} & \cellcolor{alfbest}\textbf{\ms{47.6}{0.9}} & \ms{41.7}{1.5} & \ms{38.1}{0.8} & \ms{15.5}{0.5} & \ms{42.9}{3.2} & \ms{42.3}{0.8} \\
GRPO+Skill & \ms{45.4}{1.6} & \ms{62.1}{0.4} & \ms{44.7}{0.6} & \ms{39.9}{1.6} & \ms{37.5}{0.1} & \ms{16.3}{0.8} & \ms{41.1}{6.4} & \ms{41.0}{1.1} \\
GRPO+OPSD & \cellcolor{alfbest}\textbf{\ms{48.2}{0.8}} & \cellcolor{alfsecond}\ms{63.9}{0.3} & \ms{47.4}{1.2} & \ms{42.0}{1.3} & \ms{38.7}{0.6} & \ms{18.1}{1.7} & \ms{44.0}{3.5} & \ms{43.2}{0.6} \\
OPSD & \ms{0.1}{0.1} & \ms{0.6}{0.1} & \ms{0.3}{0.0} & \ms{0.2}{0.0} & \ms{0.0}{0.0} & \ms{0.0}{0.0} & \ms{1.1}{0.5} & \ms{0.3}{0.1} \\
Skill-SD & \ms{47.4}{0.6} & \ms{63.6}{1.0} & \ms{47.1}{1.1} & \cellcolor{alfsecond}\ms{43.1}{0.9} & \ms{43.0}{1.2} & \cellcolor{alfsecond}\ms{18.8}{0.6} & \ms{42.7}{4.4} & \cellcolor{alfsecond}\ms{43.7}{1.1} \\
RLSD & \ms{46.7}{0.4} & \ms{61.0}{0.6} & \ms{45.9}{0.4} & \ms{40.2}{0.6} & \ms{40.2}{0.7} & \ms{16.2}{1.5} & \ms{39.5}{2.4} & \ms{41.4}{0.5} \\
SDAR & \ms{46.3}{1.1} & \ms{61.6}{1.6} & \ms{44.6}{0.7} & \ms{41.7}{1.3} & \cellcolor{alfbest}\textbf{\ms{45.4}{1.2}} & \cellcolor{alfbest}\textbf{\ms{19.1}{1.1}} & \cellcolor{alfsecond}\ms{44.8}{0.8} & \ms{43.4}{0.8} \\
AgentOPSD & \cellcolor{alfsecond}\ms{47.5}{0.7} & \ms{63.6}{0.7} & \cellcolor{alfbest}\textbf{\ms{47.6}{0.6}} & \ms{41.0}{1.8} & \ms{42.1}{0.7} & \ms{16.2}{0.8} & \ms{42.7}{4.6} & \ms{43.0}{1.0} \\
\textbf{RICA} & \ms{47.1}{1.0} & \cellcolor{alfbest}\textbf{\ms{64.6}{0.4}} & \cellcolor{alfsecond}\ms{47.5}{0.9} & \cellcolor{alfbest}\textbf{\ms{44.0}{0.5}} & \cellcolor{alfsecond}\ms{44.9}{0.6} & \ms{16.3}{0.9} & \cellcolor{alfbest}\textbf{\ms{46.7}{2.6}} & \cellcolor{alfbest}\textbf{\ms{44.4}{0.7}} \\
\midrule
\multicolumn{9}{c}{\textbf{Qwen3-8B}} \\
\midrule
Vanilla & 27.1 & 53.8 & 28.0 & 27.5 & 30.4 & 8.2 & 37.6 & 30.4 \\
GRPO & \ms{48.9}{0.5} & \cellcolor{alfsecond}\ms{64.9}{0.9} & \ms{44.9}{1.5} & \ms{43.2}{2.0} & \cellcolor{alfsecond}\ms{44.0}{1.2} & \cellcolor{alfsecond}\ms{21.0}{0.9} & \ms{47.5}{2.6} & \cellcolor{alfsecond}\ms{44.9}{0.5} \\
GRPO+Skill & \ms{47.8}{1.6} & \ms{62.0}{1.4} & \ms{43.5}{0.9} & \ms{39.8}{0.9} & \ms{39.5}{1.8} & \ms{16.7}{0.8} & \ms{44.0}{4.0} & \ms{41.9}{0.3} \\
GRPO+OPSD & \cellcolor{alfsecond}\ms{49.2}{1.4} & \ms{62.9}{0.5} & \ms{44.5}{0.9} & \ms{40.8}{0.8} & \ms{42.2}{1.7} & \ms{18.4}{0.7} & \cellcolor{alfsecond}\ms{48.8}{4.8} & \ms{43.8}{1.2} \\
OPSD & \ms{34.4}{1.0} & \ms{51.8}{1.0} & \ms{35.9}{0.6} & \ms{30.8}{0.5} & \ms{30.9}{0.4} & \ms{12.5}{0.0} & \ms{34.1}{6.4} & \ms{32.9}{1.3} \\
Skill-SD & \ms{47.8}{0.4} & \ms{63.7}{1.3} & \cellcolor{alfsecond}\ms{47.4}{0.8} & \ms{42.5}{1.1} & \ms{43.1}{0.5} & \ms{18.4}{1.3} & \ms{44.8}{0.8} & \ms{44.0}{0.7} \\
RLSD & \cellcolor{alfbest}\textbf{\ms{49.5}{0.8}} & \ms{62.2}{0.2} & \ms{46.5}{0.7} & \ms{39.3}{1.4} & \ms{40.4}{0.3} & \ms{15.4}{2.6} & \ms{44.3}{2.8} & \ms{42.5}{1.2} \\
SDAR & \ms{47.9}{1.8} & \ms{63.5}{1.4} & \ms{43.9}{0.7} & \ms{43.4}{2.2} & \ms{39.3}{2.4} & \ms{19.0}{1.9} & \ms{46.7}{4.4} & \ms{43.4}{2.0} \\
AgentOPSD & \ms{48.3}{1.0} & \cellcolor{alfbest}\textbf{\ms{66.1}{0.8}} & \cellcolor{alfbest}\textbf{\ms{48.2}{0.4}} & \cellcolor{alfbest}\textbf{\ms{44.9}{0.7}} & \ms{42.9}{2.3} & \cellcolor{alfbest}\textbf{\ms{21.2}{0.6}} & \ms{42.1}{5.2} & \ms{44.8}{1.0} \\
\textbf{RICA} & \cellcolor{alfsecond}\ms{49.2}{2.4} & \ms{64.5}{0.3} & \ms{46.3}{0.7} & \cellcolor{alfsecond}\ms{43.6}{1.8} & \cellcolor{alfbest}\textbf{\ms{44.6}{1.3}} & \ms{20.3}{1.6} & \cellcolor{alfbest}\textbf{\ms{49.6}{0.8}} & \cellcolor{alfbest}\textbf{\ms{45.4}{0.3}} \\
\bottomrule
\end{tabular*} \space
}
\section{Algorithm and Implementation Details}
\label{app:implementation}
\subsection{Features and RetroBank Fitting}
\label{app:fitting}
Pool tokens in the last complete \texttt{<action>}, \texttt{<search>}, or \texttt{<answer>} block, retaining whole tokens at the boundaries. For incomplete blocks, pool the text after the reasoning end tag, or the full response if that text is unavailable. CreditLens requires a complete nonempty block matching the pooled span.

Merge repeated rows for the same trajectory and turn. RetroBank retains pooled features, outcomes, lengths and row mappings for $H=8$ past batches. Each trajectory has equal weight in the feature statistics. Algorithm~\ref{alg:rica-update} gives the update order.

In Equations~\ref{eq:evidence} and~\ref{eq:fit}, $\epsilon_x=10^{-3}$, $b=4$, and $\lambda_\beta=0.10$. Fit the three coefficients without an intercept using double-precision CPU L-BFGS \citep{liu1989limited}, initialized at zero, with learning rate 0.5 and at most 100 iterations. Fitting requires at least four successes, four failures and one nondegenerate feature. Features with standard deviation below $\epsilon_x$ receive zero coefficients. A usable fit has $\|\beta\|_\infty>10^{-8}$.

\subsection{Lagged Reliability Gate}
\label{app:gate}
For each trajectory $\tau$ in batch $j$, a usable fit from earlier batches predicts $\widehat y_\tau$ by forward filtering with the batch prior $\pi_j$ and transitions $P(\pi_j)$, without a terminal potential. We record
\begin{equation}
\begin{aligned}
d_\tau&=(\pi_j-y_\tau)^2-(\widehat y_\tau-y_\tau)^2,\\
L&=\overline d-1.645\,s_d/\sqrt n.
\end{aligned}
\label{eq:gate}
\end{equation}
We pool $n$ predictions from up to 150 earlier batches with usable fits. Here $\overline d$ and $s_d$ are the sample mean and SD of the Brier gains \citep{brier1950verification}. The gate opens if $L>0$ and the prior's Brier score is nonzero. The bound is nominal because trajectories share inputs and successive fits use overlapping histories.

\subsection{Posterior Computation and Terminal Potentials}
\label{app:posterior}
The Laplace-smoothed prior $\pi(\mathcal C)$, transition matrix $P(\pi)$, emission potential $\psi_t(z)$, and unnormalized forward--backward messages $a_t(z),b_t(z)$ are defined in Equations~\ref{eq:evidence}--\ref{eq:forward} and~\ref{eq:backward}. For current-batch smoothing, the terminal potential $\psi_{\mathrm{end}}=(1-q_\tau,q_\tau)$ uses $q_\tau=y_\tau\lambda_\tau+(1-y_\tau)(1-\lambda_\tau)$. We compute all forward and backward messages in log space for numerical stability and normalize their products to obtain the state posteriors $p_t$ (Eq.~\ref{eq:backward}) and adjacent-state posteriors $\xi_t(a,b)\propto a_{t-1}(a)P_k(a,b)\psi_t(b)b_t(b)$. Historical fitting runs Eq.~\eqref{eq:forward} with $\pi_{\mathcal H}$ and $P(\pi_{\mathcal H})$ without terminal weights. Current smoothing sets reliability $\lambda_\tau$ to 0.98 for success (nearly certain on-track endpoint, $q_\tau=0.98$), 0.80 for ordinary failure (likely off-track, $q_\tau=0.20$), and 0.55 for failure at the interaction limit (a near-neutral soft constraint $q_\tau=0.45$, because productive progress can precede a turn cap). All failures retain their binary labels $y_\tau=0$ for fitting and rewards.

\subsection{Advantage Reweighting, Fallbacks, and Actor Objective}
\label{app:reweighting}
Each response inherits the trajectory's total environment reward. We subtract the penalty in Table~\ref{tab:settings} from responses with invalid actions. Let $r_t$ be the resulting reward sum for turn $t$ and $\mu_{g(t)},\sigma_{g(t)}$ the mean and SD across responses to the same input. GRPO assigns each valid token $i\in\mathcal R_t$ the advantage
\begin{equation}
A^0_{t,i}=\frac{r_t-\mu_{g(t)}}{\sigma_{g(t)}+\epsilon_A},
\qquad i\in\mathcal R_t.
\label{eq:base}
\end{equation}
In Equation~\ref{eq:base}, $\epsilon_A=10^{-6}$; the PPO clipping radius is $\epsilon_{\mathrm{PPO}}=0.2$. In Equation~\ref{eq:turnweight}, we choose the largest $\alpha\leq\alpha_{\max}=0.25$ keeping $m_t\in[1-\delta,1+\delta]=[0.5,1.5]$ ($\delta=0.5$). We compute $B_t$ on valid response positions after mapping credit back to training rows, and fall back to $m_t=1$ for a single turn or if the total budget or weighted variance $v_s$ is at most $10^{-8}$.

Use unit token weights if a span has fewer than two tokens, zero or nonuniform advantages, or maximum centered influence at most $10^{-8}$. Uniformity uses absolute tolerance $10^{-10}$ and relative tolerance $10^{-8}$. In eligible spans $s_0$ bounds weak-signal amplification. Both weighting strengths stay constant for 150 updates. The response mask excludes prompts, observations and padding from the loss.

Let $\rho_{t,i}$ be the current-to-rollout policy probability ratio conditioned on $(h_t,v_{t,<i})$, and $\bar\rho_{t,i}=\clip(\rho_{t,i},1-\epsilon_{\mathrm{PPO}},1+\epsilon_{\mathrm{PPO}})$. With fixed $\widehat A_{t,i}$, the clipped per-token PPO loss \citep{ppo} is $\ell^{\mathrm{clip}}_{t,i}=\max(-\rho_{t,i}\widehat A_{t,i},-\bar\rho_{t,i}\widehat A_{t,i})$. Using the dual-clip extension for negative advantages with ceiling $c=3.0$ \citep{ye2020mastering},
\begin{equation}
\ell^{\mathrm{PG}}_{t,i}=
\begin{cases}
\min(\ell^{\mathrm{clip}}_{t,i},-c\widehat A_{t,i}),&\widehat A_{t,i}<0,\\
\ell^{\mathrm{clip}}_{t,i},&\widehat A_{t,i}\geq0.
\end{cases}
\label{eq:ppo}
\end{equation}
After averaging $\ell^{\mathrm{PG}}_{t,i}$ over valid response tokens to form $\mathcal L_{\mathrm{PG}}$,
\begin{equation}
\mathcal L_{\mathrm{actor}}=\mathcal L_{\mathrm{PG}}
+\beta_{\mathrm{KL}}\mathcal L_{\mathrm{refKL}}-\beta_H\mathcal H.
\end{equation}
The KL term uses the reference policy and the low-variance estimator. Set $\beta_H=0.001$ and use the task-specific KL coefficients in Table~\ref{tab:settings}.

\begin{algorithm}[t]
\caption{RICA Per-Batch Policy Update}
\label{alg:rica-update}
\small
\begin{algorithmic}[1]
\REQUIRE Rollout policy, RetroBank $\mathcal H_k$, prior gate decision $g_k$.
\STATE Roll out the student on ordinary contexts and observe terminal outcomes.
\STATE Score the same tokens with the shared policy under ordinary and skill-augmented contexts.
\STATE Pool token features by decision and turn. Compute base advantages $A^0_{t,i}$.
\STATE Fit the calibrator on $\mathcal H_k$. Initialize $m_t=w_{t,i}=1$.
\IF{the fit is usable}
  \STATE Forward-filter current trajectories with the batch prior and no terminal potentials to record endpoint predictions $\widehat y_\tau$.
\ENDIF
\IF{the fit is usable and $g_k$ is open}
  \STATE Smooth the current trajectories using their outcomes. Compute $C_t$ and $m_t$.
  \STATE Apply CreditLens local reweighting to eligible tokens to obtain $w_{t,i}$.
\ENDIF
\STATE Form $\widehat A_{t,i}=A^0_{t,i}m_tw_{t,i}$ and detach it.
\STATE Update the actor with the PPO objective.
\STATE Enqueue this batch in $\mathcal H_{k+1}$ and update the next gate $g_{k+1}$ from recorded endpoint predictions.
\end{algorithmic}
\end{algorithm}

\section{Theoretical Properties}
\label{app:properties}
\begin{proposition}[Telescoping turn credit]
\label{prop:telescoping}
Turn credits satisfy $\sum_{t=1}^T C_t=p_T-\pi_k$.
\end{proposition}
\begin{proof}
For $t\geq2$, let $\xi_t(a,b)$ be the smoothed probability that $z_{t-1}=a$ and $z_t=b$. Its marginals satisfy
\begin{align}
p_t&=\xi_t(0,1)+\xi_t(1,1),\\
p_{t-1}&=\xi_t(1,0)+\xi_t(1,1).
\end{align}
Subtracting gives $C_t=\xi_t(0,1)-\xi_t(1,0)$. Summing the posterior differences from $C_1=p_1-\pi_k$ yields $\sum_{t=1}^T C_t=p_T-\pi_k$.
\end{proof}

\begin{proposition}[Exact local posterior reweighting]
\label{prop:local}
Neutralizing one token requires only the posterior at its turn. For fixed state and feature dimensions, smoothing and attribution together take $O(T+N)$ time for $T$ turns and $N$ eligible tokens, given a fitted model.
\end{proposition}
\begin{proof}
Neutralizing a token changes only the evidence at turn $t$. Let $e_t^{(-i)}$ be the evidence from $x_t^{(-i)}$, and let $\Delta_{t,i}=e_t^{(-i)}-e_t$. The new local weight divided by the original one at state $z$ is $\omega_{t,i}(z)=\exp((2z-1)\Delta_{t,i}/2)$. All other factors in the joint state distribution are unchanged. For $t\geq2$, reweighting the four entries of $\xi_t$ gives
\begin{equation}
\xi_t^{(-i)}(a,b)=
\frac{\xi_t(a,b)\omega_{t,i}(b)}{\sum_{a',b'}\xi_t(a',b')\omega_{t,i}(b')}.
\label{eq:local}
\end{equation}
For $t\geq2$, $C_t^{(-i)}=\xi_t^{(-i)}(0,1)-\xi_t^{(-i)}(1,0)$ by the marginal identity above. For $t=1$, reweight the two entries of the state marginal and subtract $\pi_k$ from the perturbed on-track probability. Each replacement changes one factor, so normalization recovers the exact perturbed posterior in constant time per token. Historical fitting separately requires repeated forward passes over the stored sequences.
\end{proof}

\begin{proposition}[Sign preservation and scalar budgets]
\label{prop:budgets}
The two weighting stages preserve every advantage sign, the trajectory's total absolute advantage, and the turn-weighted budget within each eligible decision.
\end{proposition}
\begin{proof}
Positive multipliers give $\sign(\widehat A)=\sign(A^0)$, including zero preservation. Since $\sum_tB_td_t=0$, turn weighting preserves the trajectory's absolute-advantage budget. Within an eligible decision, $\sum_iJ_{t,i}=0$ gives $\sum_iw_{t,i}=N_t$. Its uniform $A_t$ therefore satisfies $\sum_i|A_tw_{t,i}|=N_t|A_t|$. These statements concern scalar advantages before policy clipping; parameter gradients and clipped loss need not retain their original magnitude or direction.
\end{proof}

\begin{remark}[Sequence context in token influence]
\label{rem:context}
Within a turn, posterior sensitivity depends on the surrounding trajectory through a factor shared by its tokens. For $t\geq2$, let $a=\Pr(z_{t-1}=0\mid z_t=1,\mathcal E)$ and $b=\Pr(z_{t-1}=1\mid z_t=0,\mathcal E)$ under original evidence $\mathcal E$. Then
\begin{equation}
I_{t,i}=(a+b)\bigl[p_t-\sigma(\operatorname{logit}(p_t)+\Delta_{t,i})\bigr],
\end{equation}
where $\sigma$ is the logistic function (replace $a+b$ by one at $t=1$). Since $a+b>0$, influence increases strictly with $-\Delta_{t,i}=e_t-e_t^{(-i)}$. For small perturbations, $I_{t,i}\approx -c_t\Delta_{t,i}$ with $c_t=(a+b)p_t(1-p_t)$. In this approximation, Eq.~\eqref{eq:tokenweight} applied to $I_{t,i}$ is equivalent to using $-\Delta_{t,i}$ with floor $s_0/c_t$. The shared scale cancels when neither floor binds. Near posterior saturation, small $c_t$ can instead damp weight changes.
\end{remark}

\section{Experimental Setup and Reproducibility}
\label{app:setup}

\begin{table}[t]
\centering\footnotesize
\setlength{\tabcolsep}{4pt}
\renewcommand{\arraystretch}{0.95}
\begin{tabular}{lrrr}
\toprule
Setting & ALF & Search & Shop\\
\midrule
Inputs per batch & 16 & 128 & 16\\
Validation batch size & 128 & 512 & 128\\
Rollouts per input & 8 & 8 & 8\\
PPO mini-batch size & 256 & 256 & 64\\
Max prompt tokens & 2048 & 4096 & 4096\\
Max response tokens & 512 & 512 & 512\\
Context history (turns) & 2 & 4 & 2\\
Interaction limit & 50 & 4 & 15\\
Evaluation temperature & 0.4 & 0.0 & 0.4\\
Reference KL coefficient & 0.01 & 0.001 & 0.01\\
Invalid-action penalty & 0.1 & 0.01 & 0.1\\
Retrieval top-$k$ & -- & 3 & --\\
\bottomrule
\end{tabular}
\caption{Benchmark-specific RICA training and evaluation settings (shared across 4B and 8B unless noted).}
\label{tab:settings}
\end{table}

\subsection{Benchmarks and Evaluation Protocol}
\label{app:protocol}
ALFWorld has 3,553 training games in six categories. Each run samples 128 of 140 \texttt{valid\_seen} games using the environment seed and reports binary success (\texttt{won}). In WebShop's small catalog, each worker shuffles 6,910 goals by seed. Evaluation samples 128 of the first 500 indices. Training uses the remaining 6,410. Following SDAR \citep{sdar}, full completion (score 1) earns 10 and other outcomes earn 0. GRPO applies invalid-action penalties (Table~\ref{tab:settings}). RetroBank uses $y_\tau{=}\texttt{won}$. Score is mean task score on a 0--100 scale. Acc is the full completion rate (\%).

SearchQA follows Search-R1 \citep{searchr1} with 169,615 training questions (79,168 NQ and 90,447 HotpotQA), 51,713 test questions across seven subsets (Appendix~\ref{app:searchqa-full}), and local top-3 retrieval.

All skill-based methods use the same SkillBank. The self-teacher prepends general skills and selects additional skills by task type (\texttt{skills/alfworld}), product keywords (\texttt{skills/webshop}), or QA dataset and question type (\texttt{skills/search}). Evaluation omits skills. Tables~\ref{tab:main} and~\ref{tab:searchqa} report three-seed Final@150 for trained methods and the initial policy for Vanilla.

\subsection{Baseline Configurations}
\label{app:baselines}
PG denotes the policy gradient term. GRPO+Skill uses skills for both acting and scoring in training.

\begingroup
\footnotesize
\setlength{\tabcolsep}{2pt}
\noindent\begin{tabular*}{\columnwidth}{@{\extracolsep{\fill}}lcll@{}}
\toprule
Method & PG & Distillation & Reweighting \\
\midrule
GRPO & Yes & --- & --- \\
GRPO+Skill & Yes & --- & --- \\
OPSD & No & Gated gap & --- \\
GRPO+OPSD & Yes & Gap & --- \\
Skill-SD & Yes & Weighted KL & --- \\
SDAR & Yes & Gated gap & --- \\
RLSD & Yes & --- & Token gap \\
AgentOPSD & Yes & --- & Turn belief \\
RICA & Yes & --- & Turn and token \\
\bottomrule
\end{tabular*}\par
\endgroup
\smallskip

OPSD, GRPO+OPSD, and SDAR use a distillation coefficient of 0.01. Skill-SD uses importance weighting with a loss coefficient of 0.001. On WebShop, OPSD uses gate sharpness 5. For the reported GRPO+OPSD setting, override the shared default of 5 with 0 (constant gate 0.5). RLSD anneals its weight linearly from 0.5 to 0 over 100 updates.

\subsection{Optimization and Compute Overhead}
\label{app:configuration}
Across tasks and scales, RICA uses $H{=}8$, $\kappa{=}0.15$, $\lambda_\beta{=}0.10$, $\alpha_{\max}{=}0.25$, $\delta{=}0.5$, $\eta{=}0.20$, and $s_0{=}10^{-3}$. We use AdamW \citep{loshchilov2019decoupled} (constant learning rate $10^{-6}$, weight decay 0.01, gradient clipping at 1.0), one PPO epoch per update, $\epsilon_{\mathrm{PPO}}{=}0.2$, dual clipping at $c{=}3$ \citep{ye2020mastering}, $\beta_H{=}0.001$, and low-variance reference KL. We use veRL \citep{sheng2025hybridflow} with FSDP and vLLM \citep{kwon2023efficient}. Rollouts use \texttt{bfloat16}, temperature 1, \texttt{<reason>} tags, \texttt{enable\_thinking=false}, and tensor parallelism 2 (1 on SearchQA 4B).

Across benchmarks, 150 updates on eight A100s average 24 hours at 4B and 30 at 8B (192 and 240 GPU-hours per run).

\paragraph{Computational overhead.}
On ALFWorld 4B, median times over 150 steps are 634.2\,s overall, 375.2\,s for rollouts, 111.2\,s for PPO, and 70.4\,s for rescoring. Fitting, smoothing, and CreditLens take 4.35\,s median (4.09\,s mean), under 0.7\% of the median step time.

\section{Additional Empirical Results}
\label{app:additional}
\subsection{Full Training Dynamics}
\label{app:curves}
\begin{figure*}[p]
\centering
\includegraphics[width=\textwidth]{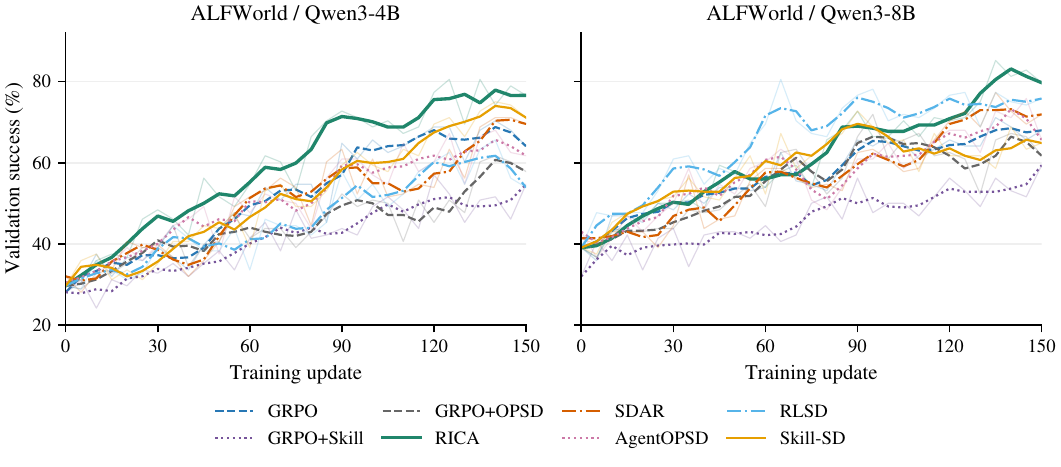}
\caption{ALFWorld validation success for eight methods at 4B and 8B. Faint lines show individual evaluations; prominent lines show three-point moving averages from the same run.}
\label{fig:alfcurves-all}
\end{figure*}

\begin{figure*}[p]
\centering
\includegraphics[width=\textwidth]{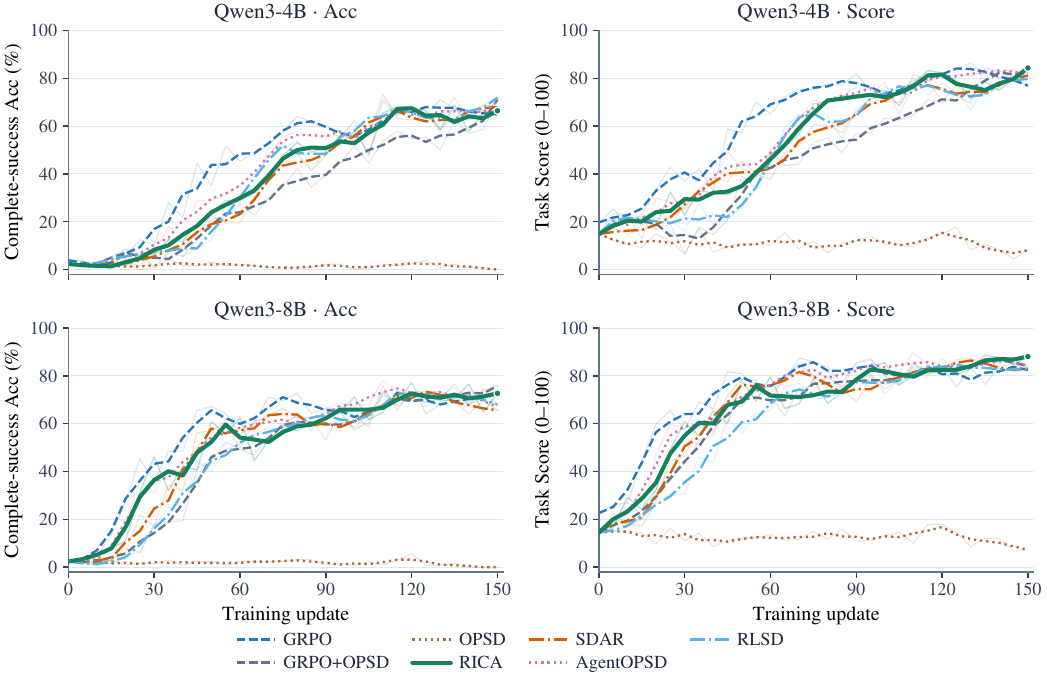}
\caption{WebShop complete-success Acc (left) and Score (right) for seven methods at 4B and 8B. Faint lines show individual evaluations and bold lines show three-point moving averages.}
\label{fig:webcurves}
\end{figure*}

Figures~\ref{fig:alfcurves-all} and~\ref{fig:webcurves} show ALFWorld and WebShop validation curves at both scales.

\clearpage
\subsection{Credit Mechanism Diagnostics}
\label{app:diagnostic-protocol}
\paragraph{Diagnostic run scope and numerical invariants.}
Section~\ref{sec:mechanism} and Figure~\ref{fig:turn-progress} analyze a logged ALFWorld Qwen3-4B training run with full state and token diagnostics (seed~0, 150 updates, 128 trajectories/update, Final@150 $= 74.2\%$, 95/128). This diagnostic run is separate from the three runs summarized in Table~\ref{tab:main}. Across 3,619,150 total action tokens (2,817,735 measured during gated updates), 1,214,528 tokens (43.1\% of measured; 33.6\% of all) receive non-unit weights. Multipliers stay within their theoretical bounds ($m_t \in [0.704, 1.297]$, $w_{t,i} \in [0.80, 1.20]$), and empirical conservation errors match double-precision roundoff (maximum action mean weight error $3.33\times 10^{-16}$, maximum action budget relative error $3.86\times 10^{-16}$), consistent with Proposition~\ref{prop:budgets}.

\begin{table}[ht]
\centering\footnotesize
\setlength{\tabcolsep}{3pt}
\renewcommand{\arraystretch}{1.0}
\begin{tabular*}{\columnwidth}{@{\extracolsep{\fill}}lrrrrr@{}}
\toprule
Updates & Prior$\downarrow$ & RetroB.$\downarrow$ & Gain$\uparrow$ & Wins & AUROC \\
\midrule
2--50    & 0.2231 & 0.2224 & $+0.0007$ & 28/49  & 0.514 \\
51--100  & 0.2378 & 0.2318 & $+0.0059$ & 45/50  & 0.521 \\
101--150 & 0.2199 & 0.2094 & $+0.0105$ & 50/50  & 0.591 \\
\midrule
Overall  & 0.2269 & 0.2212 & $+0.0057$ & 123/149 & 0.542 \\
\bottomrule
\end{tabular*}
\caption{RetroBank on ALFWorld 4B across 149 batches (19,072 trajectories). Wins count batches with lower Brier score than the batch Laplace prior $\pi_j$. Equation~\eqref{eq:gate} gives a nominal one-sided 95\% lower bound of $+0.0052$ on overall gain. AUROC is averaged across batches.}
\label{tab:brier-stages}
\end{table}

\paragraph{Calibration and ranking across training stages.}
For Table~\ref{tab:brier-stages}, RetroBank uses the same batch Laplace prior $\pi_j$ as the comparator. It fits its coefficients on earlier batches and predicts outcomes without per-trajectory terminal potentials. Brier gain measures the reduction in mean squared prediction error, while within-batch AUROC measures how well the predictions rank successes above failures. Mean within-batch AUROC rises from 0.514 in the first stage to 0.591 in the last (0.542 overall).

\newpage
Pooling the last eight batches (updates 143--150, $N{=}1{,}024$), we group trajectories into quintiles by predicted success $\widehat y_\tau$. Observed success increases monotonically from 43.1\% to 55.6\%, 68.8\%, 69.3\%, and 85.9\% (pooled AUROC $=0.686$).

\paragraph{Terminal conditioning at the turn limit.}
In these eight batches, all 363 failures reached the 50-turn cap, as did two of the 661 successful trajectories, both of which succeeded on the final turn. Thus stopping time is informative, and the pooled AUROC cannot separate progress from length. Ranking by $\Delta=\widehat y_\tau-\pi_j$ gives a pooled AUROC of $0.576$. In Q1 ($\overline\Delta{=}{-}0.076$), 67.2\% reach the cap (33.3\% success, 42.7 mean turns), compared with 16.6\% in Q2 ($\overline\Delta{=}{+}0.016$, 83.9\% success, 19.0 turns) and 38.5\% in Q5 ($\overline\Delta{=}{+}0.037$, 61.5\% success, 34.0 turns). For failures at the cap, RICA retains the failure label but uses a near-neutral terminal potential ($\lambda_\tau{=}0.55$).

\begin{table*}[t]
\centering
\renewcommand{\arraystretch}{1.15}
\setlength{\tabcolsep}{2pt}
\searchQASubsetTable
\caption{SearchQA accuracy by subset (\%). Avg is the unweighted mean across seven subsets. \seedTableNote{} Mint marks first place and amber marks second place within each scale, including ties.}
\label{tab:searchqa-full}
\end{table*}

\paragraph{Token localization and weighting direction.}
Every five updates, up to eight spans with the largest weight deviations are logged (192 spans across 160 trajectories). We construct an identically parameterized raw-gap control by substituting $g_{t,i}=\ell^T_{t,i}-\ell^S_{t,i}$ for $I_{t,i}$ in Eq.~\eqref{eq:tokenweight} ($\eta{=}0.20, s_0{=}10^{-3}$, matching the \emph{Raw gap token weights} ablation in Table~\ref{tab:ablation-plan}). Both weighters select the same peak token in 189/192 spans (98.4\%) and show comparable lexical concentration on action verbs and entities vs.\ function words and numerical indices (excluding whitespace/markup): $0.0784$ vs.\ $0.0571$ ($+37.3\%$, diff $+0.0213$, 95\% trajectory-bootstrap CI $[0.0139, 0.0284]$) for CreditLens, and $0.0781$ vs.\ $0.0560$ ($+39.4\%$, diff $+0.0221$, CI $[0.0149, 0.0293]$) for raw gap. Their key divergence is directional: on 76/189 same-peak spans (40.2\%, CI $[33.2\%, 47.3\%]$) and 62/167 unique lexical peaks (37.1\%, CI $[29.6\%, 44.5\%]$; 3/27/32 across updates 1--50, 51--100, and 101--150), the two weights fall on opposite sides of one. In all 62 lexical reversals, the centered raw gap is positive. Across all 121 gated updates, mean batch Pearson correlation between CreditLens influence and raw signed gap is $r{=}0.411$ (median $0.423$).

\newpage
\subsection{SearchQA Results by Subset}
\label{app:searchqa-full}
The single-hop test sets are NQ (3,610 questions) \citep{kwiatkowski2019natural}, TriviaQA (Triv, 11,313) \citep{joshi2017triviaqa}, and PopQA (Pop, 14,267) \citep{mallen2023popqa}.
\newpage
\noindent The multi-hop test sets are HotpotQA (Hotp, 7,405) \citep{yang2018hotpotqa}, 2WikiMultiHopQA (2Wk, 12,576) \citep{ho2020constructing}, MuSiQue (MuS, 2,417) \citep{trivedi2022musique}, and Bamboogle (Bam, 125) \citep{press2023measuring}. Table~\ref{tab:searchqa} averages the subset means displayed in Table~\ref{tab:searchqa-full} within each group.

\end{document}